%% file: main.tex
\documentclass{article}
\usepackage{ssrlm,times}
\usepackage[utf8]{inputenc}
\usepackage[T1]{fontenc}
\usepackage{amsmath,amssymb}
\usepackage{graphicx}
\usepackage{xcolor,colortbl}
\usepackage{booktabs,multirow}
\usepackage{microtype}
\usepackage{caption}
\usepackage{hyperref}

\definecolor{lm_purple}{RGB}{227,227,240}
\newcommand{\M}{SSR-LM}

\title{\Large A Structure-Aware Pre-trained Language Model\\Can Improve RNA Secondary Structure Prediction}

\newcommand{\paperauthors}{Hao Wu, Hongtai Jing, Tao Shen, Sheng Xu, Yu Cheng, Siqi Sun}
\author{Hao Wu\textsuperscript{1,2,}\thanks{These authors contributed equally.}\hspace{0.3em},
Hongtai Jing\textsuperscript{1,*},
Tao Shen\textsuperscript{1},
Sheng Xu\textsuperscript{1,2},
Yu Cheng\textsuperscript{3},
Siqi Sun\textsuperscript{1,2}\thanks{Corresponding author.} \\[0.3em]
\textsuperscript{1}Fudan University \quad
\textsuperscript{2}Shanghai AI Laboratory \\
\textsuperscript{3}Nanyang Technological University \\[0.25em]
{\normalfont\texttt{hwu24@m.fudan.edu.cn}\quad\texttt{siqisun@fudan.edu.cn}}}

\hypersetup{
    hidelinks,
    pdftitle={A Structure-Aware Pre-trained Language Model Can Improve RNA Secondary Structure Prediction},
    pdfauthor={\paperauthors}
}

\ssrlmfinalcopy
\begin{document}

\maketitle
\pagestyle{plain}
\thispagestyle{plain}

\begin{abstract}

Accurate prediction of RNA secondary structure is a fundamental yet challenging task in computational biology, crucial for deciphering RNA's functional capabilities.
While recent deep learning methods show promise, they are often limited by their failure to explicitly integrate structural information during pre-training and by the scale of their models and datasets. Here, we introduce the Secondary Structure-Aware RNA Language Model (SSR-LM), a 650M-parameter language model pre-trained on 1.1 billion RNA sequences.
Our Secondary Structure-Aware Span Masking (SSM) pre-training task explicitly integrates structural motifs into the model.
To address the lack of a comprehensive benchmark for evaluating model performance on real structures, we construct a new, large-scale PDB-derived RNA secondary structure dataset, three times larger than existing ones.
Comprehensive evaluation demonstrates that SSR-LM achieves state-of-the-art performance, attaining an F1 score of $0.754$ on our new PDB benchmark and $0.635$ on the CASP16 blind test set, showcasing its robust performance.
Code repository: \url{https://github.com/ASIWU/SSR-LM}.

\end{abstract}

\section{Introduction}
Ribonucleic acid (RNA) plays an important role in the central dogma of molecular biology, participating in diverse biological processes such as gene regulation, protein synthesis, and catalysis~\citep{tinoco1999rna}. The secondary structure of RNA, defined by intramolecular base pairing via hydrogen bonds, gives rise to characteristic structural motifs including hairpins, loops, bulges, and pseudoknots~\citep{tinoco1999rna,higgs2000rna}. These structural elements are critical determinants of RNA stability, its interactions with proteins and other biomolecules, and ultimately, its functional roles within cellular processes~\citep{mathews2010folding}. Consequently, a thorough understanding of RNA secondary structure is vital for deciphering its diverse biological functions. However, the experimental determination of RNA structures can be time-consuming and resource-intensive, motivating the development of computational approaches~\citep{deigan2009accurate,low2010shape}.

Thermodynamic modeling and deep learning offer faster, more scalable approaches to structure prediction, particularly for long or novel RNA sequences. Thermodynamic methods, such as those implemented in the widely used ViennaRNA package~\citep{lorenz2011viennarna}, employ dynamic programming algorithms to predict the most stable structure by minimizing free energy based on established parameters. These methods are foundational for RNA structure prediction. However, for certain structured ncRNAs with intricate topologies such as complex pseudoknots, where deep learning has shown promise, these methods face challenges, motivating the development of complementary approaches. Deep learning methods, including convolutional neural networks (CNNs)~\citep{sato2021rnamxfold2,fu_ufold_2022} and recurrent neural networks (RNNs)~\citep{singh2019spotrna}, have demonstrated promise by learning complex patterns directly from RNA sequence data. However, their performance is frequently constrained by the quality and quantity of labeled training data.

Significant advancements in natural language processing (NLP) have established pre-trained language models (PLMs) as powerful tools for modeling RNA structure. The proliferation of high-throughput sequencing technologies has generated vast quantities of unlabeled RNA sequences, creating an ideal resource for training these models. While existing RNA language models, such as RNA-FM~\citep{rnafm}, have demonstrated initial success in secondary structure prediction, there is still considerable room for improvement. Many current models rely on standard pre-training objectives such as masked language modeling (MLM) and use only ncRNA sequences for pre-training. MLM alone may be insufficient for learning complex structural relationships because it does not explicitly incorporate structural information during pre-training. Although some approaches incorporate structural features~\citep{yin2024ernie}, the strategy of deeply embedding structural motifs within the pre-training tasks themselves—a technique that has shown significant benefits in analogous protein modeling~\citep{su2023saprot,hayes2025simulating}—is not yet widely adopted for RNA. Furthermore, these models are sometimes constrained by smaller training datasets or limited model parameters~\citep{rnafm,penic2024rinalmo}.

To overcome these limitations, we introduce \textbf{\M} (Secondary Structure-Aware RNA Language Model), a 650M-parameter pre-trained RNA language model. \M~is pre-trained on an extensive dataset of \textbf{1.1 billion} RNA sequences and utilizes the LLaMA2 architecture~\citep{Llama2}.  To instill a deep understanding of RNA's structural principles, we introduce a novel structure-aware pre-training task called Secondary Structure-Aware Span Masking. In SSM, we mask a contiguous span of nucleotides within one strand of a structural element, such as an RNA stem. This task forces the model to move beyond local context; to accurately reconstruct the masked region, it must identify the complementary partner strand—often distant in the primary sequence—and apply the rules of base pairing. This objective effectively reframes self-supervised learning from simple token prediction to a puzzle of structural completion. Consequently, the model is compelled to learn representations that encode the long-range interactions governing RNA architecture, providing a powerful inductive bias for downstream structure-dependent tasks.

We evaluate our approach on established public benchmarks for RNA secondary structure prediction. To enable more robust evaluation, we developed a larger benchmark dataset derived from the Protein Data Bank (PDB). We also extend our evaluations to MSA-free RNA tertiary structure prediction. Remarkably, \M{} exhibits exceptional accuracy in these challenging tasks, underscoring the significant value of pre-training with explicit secondary structure awareness. Our contributions can be summarized as follows:

\begin{itemize}
    \item \textbf{Novel Pre-training Task}: We introduce SSM, a new pre-training task where the model masks important structural spans and learns to recover them. We demonstrate the effectiveness of this approach through comprehensive experiments.
    \item \textbf{Large-Scale Structure-Aware Model}: We developed \M, a 650M-parameter RNA PLM, pre-trained on an extensive dataset of 1.1 billion RNA sequences using our SSM task. Comprehensive evaluations demonstrate its SOTA performance in both RNA secondary and MSA-free tertiary structure prediction. Furthermore, our results highlight the benefits of the model's large parameter scale and the extensive pre-training dataset.
    \item \textbf{New PDB-derived Benchmark Dataset}: We construct and release a new and larger benchmark dataset for RNA secondary structure prediction, derived from the PDB. This dataset aims to facilitate more rigorous model evaluation.
\end{itemize}

\section{Related Work}

\subsection{Energy-based Folding Methods}
Traditional RNA secondary structure prediction methods, such as RNAstructure~\citep{reuter2010rnastructure}, CONTRAfold~\citep{do2006contrafold} and others~\citep{zuker2003mfold,lorenz2011viennarna}, use dynamic programming to find the structure with the minimum free energy (MFE). They depend on thermodynamic parameters that come from experimental data. However, these parameters are limited. The experiments cannot capture all the details of RNA interactions under different biological conditions~\citep{shi2014rnaprogress}. MXfold2~\citep{sato2021rnamxfold2} is a more recent method that uses deep learning to improve the energy parameters. It learns new parameters and then puts them into the dynamic programming framework.

\subsection{Deep Learning-based Folding Methods}
Recent progress in deep learning has led to new approaches for RNA secondary structure prediction. SPOT-RNA~\citep{singh2019spotrna} is a method that uses deep learning for this task. It combines ResNet and bi-LSTM architectures with a sigmoid function. Other methods integrate deep learning with energy-based models. For example, MXfold~\citep{akiyama2018max}, CDPfold~\citep{zhang2019new}, and MXfold2~\citep{sato2021rnamxfold2} all combine traditional models with deep learning techniques to improve predictions. E2Efold~\citep{chen2020e2efold} learns unrolled algorithms to predict RNA structures and adds constraints to make the output valid. UFold~\citep{fu_ufold_2022} uses a U-Net architecture to further improve performance.

\subsection{Language Model-based Folding Methods}
Pre-trained language models have introduced novel avenues for RNA secondary structure prediction, primarily by leveraging self-supervised pre-training on extensive sequence datasets. RNA-FM~\citep{rnafm} pioneered the application of PLMs to the secondary structure prediction task. ERNIE-RNA~\citep{yin2024ernie} significantly enhanced structural awareness by integrating base-pairing constraints, thereby achieving high F1 scores through the explicit modeling of complex interactions. RiNALMo~\citep{penic2024rinalmo} highlighted the benefits of model scale, with its larger model size enabling superior performance and generalization over specialized deep learning methods on unseen RNA families.

\section{SSR-LM}

\begin{figure}[t]
    \centering
    \includegraphics[width=1\linewidth]{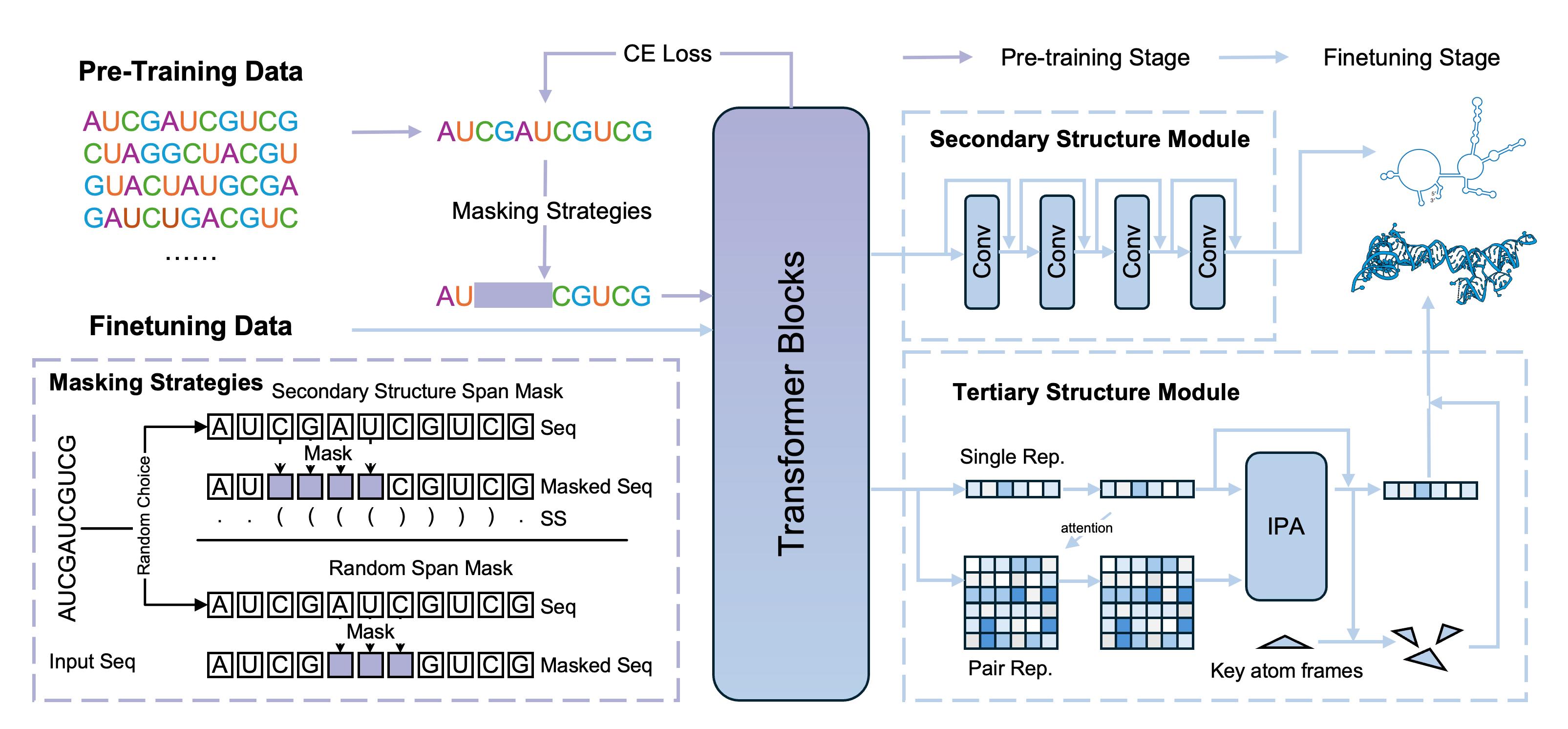}
    \caption{Overview of the SSR-LM model architecture. The model consists of a pre-training stage and a fine-tuning stage (purple and blue arrows, respectively). During the pre-training stage, diverse RNA sequences are masked by secondary structure-aware span masking or random span masking, and then the model learns to reconstruct the original sequences. The model incorporates a Secondary Structure Module and a Tertiary Structure Module to predict secondary or tertiary RNA structures.}
    \label{fig:framework}
\end{figure}
\subsection{Model Architecture}

The architecture of \M{} is shown in Figure~\ref{fig:framework}. Specifically, \M{} is based on the LLaMA2 encoder~\citep{Llama2}, employing a stack of Transformer encoder blocks. We denote the number of layers as $L$, the hidden dimension size as $D$, and the number of grouped-query attention (GQA) heads as $H$. We report results primarily for one model size: $\textbf{\M}$ ($L\text{=}33$, $D\text{=}1280$, $H\text{=}20$, approximately 650M parameters). For the ablation studies, we developed two smaller models: $\textbf{\M}_{\textbf{s}}$ ($L\text{=}6$, $D\text{=}288$, $H\text{=}6$, approximately 8M parameters) and $\textbf{\M}_{\textbf{m}}$ ($L\text{=}12$, $D\text{=}1056$, $H\text{=}12$, approximately 150M parameters). Each Transformer encoder block consists of two RMSNorm layers, $H$ GQA heads, and a feedforward network that utilizes SwiGLU activation.

\subsection{Pre-training SSR-LM}

We pre-train SSR-LM using a masked language modeling objective, leveraging two distinct masking strategies detailed below. More details can be found in \autoref{sec:appendix}.

\subsubsection{Masking Strategies}
Let $X = (x_1, x_2, \ldots, x_n)$ be a sequence of input tokens, and $S = (s_1, s_2, \ldots, s_n)$ be its corresponding secondary structure sequence, where each $s_i \in \{ \text{`('}, \text{`.'}, \text{`)'} \}$.

\textbf{Span Masking (SM)}\quad This is the standard T5~\citep{raffel2020exploring} masking strategy, serving as the baseline for our method. This strategy does not consider secondary structure information. We corrupt approximately 15\% of the tokens in a sequence by randomly selecting spans of tokens. Each chosen span, $(x_i, \ldots, x_{i+j})$, where $j$ is a hyperparameter determining the span length offset, is replaced by a \texttt{[MASK]} token.

\textbf{Secondary Structure-Aware Span Masking (SSM)}\quad
This strategy identifies tokens for masking based on the secondary structure sequence $S$. Let $\mathcal{Y}$ be the set of tokens selected for masking by SSM. The tokens in $\mathcal{Y}$ are identified as follows:
\begin{itemize}
    \item If a token $s_i = \text{`('}$: A span of tokens $(x_i, x_{i+1}, \ldots, x_k)$ is identified where all structural elements $s_p = \text{`('}$ for $i \le p \le k$, and $s_{k+1} \neq \text{`('}$ (or $k=n$). All tokens within this identified opening structural span are added to $\mathcal{Y}$.
    \item If a token $s_i = \text{`)'}$: A span of tokens $(x_k, \ldots, x_{i-1}, x_i)$ is identified where all structural elements $s_p = \text{`)'}$ for $k \le p \le i$, and $s_{k-1} \neq \text{`)'}$ (or $k=1$). All tokens within this identified closing structural span are added to $\mathcal{Y}$.
    \item If a token $s_i = \text{`.'}$, the token $x_i$ is masked using SM.
\end{itemize}
All selected tokens in $\mathcal{Y}$ are replaced with the \texttt{[MASK]} symbol. SSM encourages the model to capture dependencies in structural base pairs by masking one side of each pair, while tokens outside paired regions are handled with SM.

\subsubsection{Pre-training Objective}

During the pre-training process, each batch samples ncRNA and non-ncRNA from the pre-training dataset at a ratio of \textbf{1:1}. For ncRNA, there is a 50\% probability of selecting secondary structure-aware span masking and a 50\% probability of selecting span masking. For the non-ncRNA, span masking is applied. The model is trained to predict the original tokens for all masked positions using a standard masked language model objective. The loss function is defined as:
\begin{equation}
\mathcal{L}_{\text{MLM}} = - \sum_{k \in \mathcal{M}} \log P(x_k | X_{\setminus \mathcal{M}}),
\end{equation}

where $\mathcal{M}$ is the set of indices of all masked tokens (selected either by SM or SSM), and $X_{\setminus \mathcal{M}}$ denotes the sequence of unmasked tokens.

\subsubsection{Pre-training Data}
The pre-training dataset is sourced from the MARS database~\citep{chen2024mars}, a comprehensive RNA database containing 1.7 billion sequences from sources including RNAcentral, MG-RAST, Genome Warehouse, MGnify, and the NCBI nucleotide database and its associated subsets. For sequence standardization, we replaced uracil (U) with thymine (T) across all DNA sequences, thereby limiting the dataset to four tokens: `A', `C', `G', and `T'. We then used MMseqs2 to remove redundant sequences that shared 80\% or greater similarity, reducing the dataset to \textbf{1.1 billion} sequences. This refined collection includes \textbf{3.1 million} ncRNA sequences. We predicted their secondary structures using CONTRAfold~\citep{do2006contrafold} and subsequently used these sequences for the SSM task. A discussion on the choice of CONTRAfold for structure prediction is provided in \autoref{sec:appendix}.

\subsection{Fine-tuning \M}

\subsubsection{Unsupervised Secondary Structure Prediction}
To assess the model's unsupervised learning capabilities for secondary structure prediction, we adapt the strategy proposed by ESMFold~\citep{lin2023evolutionary}, which uses a logistic regression model to identify base pairing from attention maps. The probability of a contact $c_{ij}$ between nucleotides \(i\) and \(j\) is defined as:
\begin{equation}
    p(c_{ij}) = \left( 1 + \exp \left( -\beta_0 - \sum_{l=1}^{L} \sum_{h=1}^{H} \beta_{hl} a_{ij}^{hl} \right) \right)^{-1}.
\end{equation}
Here, \( c_{ij} \) is a Boolean random variable indicating whether nucleotides \( i \) and \( j \) are in contact. Our Transformer model has \( L \) layers, each with \( H \) attention heads. \( A^{hl} \) denotes the symmetrized and Average Product Correction (APC)-corrected attention map for the \( h \)-th attention head in the \( l \)-th layer, and \( a_{ij}^{hl} \) is the specific value from this map at position \( (i,j) \). We fit the parameters \( \beta \) without backpropagating gradients through the attention weights.

\subsubsection{Supervised Secondary Structure Prediction}
For a fair comparison with other RNA language models, we use the same ResNet architecture for the supervised secondary structure prediction head. The pre-trained \M{} model processes an RNA sequence of length \( L \) to generate an \(L \times D\) embedding matrix. This embedding then serves as input to ResNet, which outputs an \(L \times L\) matrix representing the predicted base-pairing probabilities for the secondary structure.

\subsubsection{Tertiary Structure Prediction}
RNA secondary structure provides the fundamental scaffold for its tertiary arrangement. Given this foundational role, and to further validate the quality of the embeddings learned by the language model, we extend our experiments to tertiary structure prediction. We adapt the RhoFold~\citep{shen2024accurate} architecture to use embeddings from \M{} directly. First, the pre-trained \M{} model processes an RNA sequence to produce RNA embeddings. These embeddings are then used as input to the adapted RhoFold pipeline, replacing the original LM embeddings and completely excluding any MSA features. Throughout this process, the \M{} embeddings remain frozen. Within this framework, the structure module processes these embeddings to update both single and pair representations. Finally, the invariant point attention (IPA) module uses the updated representations to compute the rotation and translation matrices for each structural frame and then to predict the tertiary structure.

\section{Experiments}

\begin{table}[tb]
    \caption{Secondary structure prediction results. Bold text marks the best reported value in each column. Purple shading highlights \M{} results.}
    \label{tab:testV1}
    \centering
    \setlength{\tabcolsep}{1.4mm}
    \resizebox{0.95 \columnwidth}{!}{
    \begin{tabular}{c c c c c c c c c c}
    \toprule
    \multicolumn{10}{c}{\textbf{\textit{Non-PDB-derived Datasets}}} \\
    \midrule
    & \multirow{2}{*}{\textbf{Methods}} & \multicolumn{4}{c}{\textbf{ArchiveII}} & \multicolumn{4}{c}{\textbf{bpRNA}} \\
    \cmidrule(lr){3-6} \cmidrule(lr){7-10}
    & & \textit{Precision} & \textit{Recall} & \textit{F1 Score} & \textit{AUPRC} & \textit{Precision} & \textit{Recall} & \textit{F1 Score} & \textit{AUPRC} \\
    \midrule
    {{\shortstack{\textbf{Thermodynamic} \\ \textbf{Method}}}}
& \raisebox{1ex}{CONTRAfold} & \raisebox{1ex}{ 0.695} & \raisebox{1ex}{0.651} & \raisebox{1ex}{ 0.665} & \raisebox{1ex}{0.571} & \raisebox{1ex}{0.528} & \raisebox{1ex}{ 0.655} & \raisebox{1ex}{ 0.567} & \raisebox{1ex}{0.468} \\
\cmidrule(lr){1-10}
    \multirow{5}{*}{{\shortstack{\textbf{Deep Learning}\\ \textbf{Methods}}}}
    &$\text{SPOT-RNA}$  &  0.743	& 0.726	& 0.711	& 0.963 &  0.594	& 0.693	& 0.619 & 0.652 \\
    & $\text{UFold}$ & 0.887	& 0.928	& 0.905	& 0.931 & 0.521 	&  0.588	& 0.553 & 0.398 \\
    & $\text{RNA-FM}$ & 0.933	& 0.919	& 0.923	& 0.928 & 0.751	& 0.674	& 0.689 & 0.686 \\
    & $\text{ERNIE-RNA}$ & 0.960	& 0.955	& 0.956	& 0.954 & 0.775	& 0.718	& 0.738 & 0.723 \\
    & $\text{RiNALMo}$ & 0.962	& 0.941	& 0.950	& 0.962 & 0.714	& 0.710	& 0.705 & 0.731 \\
    \cmidrule(lr){1-10}
    \textbf{Ours}& \cellcolor{lm_purple}\M{} & \cellcolor{lm_purple}\textbf{0.964}	& \cellcolor{lm_purple}\textbf{0.961}	& \cellcolor{lm_purple}\textbf{0.961}	& \cellcolor{lm_purple}\textbf{ 0.973} & \cellcolor{lm_purple}\textbf{0.813}	& \cellcolor{lm_purple}\textbf{0.732}	& \cellcolor{lm_purple}\textbf{0.747} & \cellcolor{lm_purple}\textbf{0.778} \\
    \midrule
    \multicolumn{10}{c}{\textbf{\textit{PDB-derived Datasets}}} \\
    \midrule
    & \multirow{2}{*}{\textbf{Methods}} & \multicolumn{4}{c}{\textbf{Atom-1}} & \multicolumn{4}{c}{$\textbf{PDB}_{2023}$} \\
    \cmidrule(lr){3-6} \cmidrule(lr){7-10}
    & & \textit{Precision} & \textit{Recall} & \textit{F1 Score} & \textit{AUPRC} & \textit{Precision} & \textit{Recall} & \textit{F1 Score} & \textit{AUPRC} \\
    \midrule
    {{\shortstack{\textbf{Thermodynamic} \\ \textbf{Method}}}}
& \raisebox{1ex}{CONTRAfold} & \raisebox{1ex}{\textbf{0.933}} & \raisebox{1ex}{0.614} & \raisebox{1ex}{0.677} & \raisebox{1ex}{0.847} & \raisebox{1ex}{0.699} & \raisebox{1ex}{0.599} & \raisebox{1ex}{0.640} & \raisebox{1ex}{0.630} \\
    \cmidrule(lr){1-10}
    \multirow{5}{*}{{\shortstack{\textbf{Deep Learning}\\ \textbf{Methods}}}}
    &$\text{SPOT-RNA}$  & 0.867	& 0.801	& 0.832	& 0.846 & 0.690	& 0.672	& 0.680 & 0.665 \\
    & $\text{UFold}$ & 0.830	& 0.760	& 0.789	& 0.687 & 0.703	& 0.554	& 0.612 & 0.461 \\
    & $\text{RNA-FM}$ & 0.843	& 0.840	& 0.824	& 0.810 & 0.788	& 0.666	& 0.699 & 0.654 \\
    & $\text{ERNIE-RNA}$ & 0.818	& 0.624	& 0.693	& 0.751 & 0.670	& 0.558	& 0.592 & 0.601 \\
    & $\text{RiNALMo}$ & 0.860	& 0.759	& 0.802	& 0.838 & 0.697	& 0.547	& 0.605 & 0.591 \\
    \cmidrule(lr){1-10}
    \textbf{Ours} & \cellcolor{lm_purple}\M{} & \cellcolor{lm_purple}0.891	& \cellcolor{lm_purple}\textbf{0.874}	& \cellcolor{lm_purple}\textbf{0.861}	& \cellcolor{lm_purple}\textbf{0.861} & \cellcolor{lm_purple}\textbf{0.818}	& \cellcolor{lm_purple}\textbf{0.712}	& \cellcolor{lm_purple}\textbf{0.754} & \cellcolor{lm_purple}\textbf{0.742} \\
    \bottomrule
    \end{tabular}
    }

    \end{table}

\subsection{Experimental Setup}
\subsubsection{Datasets}

\textbf{Non-PDB-derived Datasets}\quad
Our evaluation utilized two widely adopted non-PDB-derived datasets: ArchiveII and bpRNA. The ArchiveII dataset~\citep{mathews2019benchmark} comprises 3,975 RNA sequences spanning 10 distinct classes. The bpRNA dataset~\citep{danaee2018bprna} contains 13,419 sequences, which are randomly split into training (10,814), validation (1,300), and test (1,305) sets.

\textbf{PDB-derived Datasets}\quad We build and evaluate our model on three datasets: $\text{PDB}_{2023}$, Atom-1~\citep{boyd2023atom}, and CASP16. The $\text{PDB}_{2023}$ dataset is curated following the data processing methodology of SPOT-RNA~\citep{singh2019spotrna}, incorporating RNA structures deposited in the PDB prior to April 2023 (see \autoref{sec:appendix}). This procedure yields 602 unique sequences (a nearly threefold increase compared to previous benchmarks), which were randomly split into training, validation, and test sets (424, 61, and 117 sequences, respectively). The Atom-1 dataset consists of 1,435 high-resolution monomeric RNA secondary structures, focusing exclusively on Watson-Crick (WC) base pairs and excluding regions with multiple junctions. Our Atom-1 test split contains 112 structures organized into 57 clusters, all published after May 1, 2020. The CONTRAfold results are computed on the subset of 106 structures with available saved predictions. Finally, the CASP16 dataset serves as a blind test set. We excluded all homo-oligomeric targets for which all evaluated methods yielded an F1 score close to 0; therefore, the final test set contains 8 targets (see \autoref{sec:appendix}).

\textbf{Tertiary Structure Dataset}\quad
For training the tertiary structure prediction model, we utilized a distinct set of 5,024 RNA chains sourced from the PDB. To ensure a fair comparison, both \M{} and RNA-FM are trained for this task using identical experimental protocols and datasets. We curated a hard test set composed of 29 RNA structures from RNA-Puzzles~\citep{bu2025rna} and six natural RNA targets from CASP15 (see \autoref{sec:appendix}). The training set for tertiary structure prediction is meticulously constructed to ensure no structural overlap with any of the defined test datasets.

\subsubsection{Implementation Details}
All training details and evaluation metrics, including hyperparameter settings and fine-tuning schedules, are provided in \autoref{sec:appendix}. For all supervised experiments involving PDB-derived datasets, the model checkpoints were initialized with weights obtained from fine-tuning on the bpRNA dataset~\citep{singh2019spotrna}. For the unsupervised secondary structure prediction experiments conducted on $\text{PDB}_{2023}$, we use 20 RNA sequences for training, 20 for validation, and the remaining sequences for testing~\citep{lin2023evolutionary}. Evaluation metrics include Precision, Recall, F1 score, AUPRC, and lDDT.

\subsection{Secondary Structure Prediction}

\subsubsection{Standard Secondary Structure Prediction}

\textbf{Performance on Non-PDB-derived Datasets}\quad
We initially evaluate model performance on standard secondary structure prediction tasks using the ArchiveII and bpRNA datasets. As depicted in Table~\ref{tab:testV1}, \M{} consistently surpassed existing methods on the ArchiveII dataset. Specifically, \M{} achieves a leading F1 score of 0.961 and an AUPRC of 0.973, outperforming all other benchmarked models. For context, the next best-performing model, ERNIE-RNA, obtained an F1 score of 0.956. On bpRNA, \M{} leads across all metrics (F1 0.747, AUPRC 0.778), exceeding the next-best AUPRC (RiNALMo) by 4.7 percentage points.

\textbf{Performance on PDB-derived Datasets}\quad
We next evaluate performance on PDB-derived datasets. As shown in Table~\ref{tab:testV1}, \M{} has the highest reported F1 scores on both benchmarks. On Atom-1, its F1 score of 0.861 exceeds the next-best result, SPOT-RNA's 0.832, by 0.029. On the 106-structure Atom-1 subset with saved CONTRAfold predictions, a probability threshold of 0.5 yields precision of 0.933, recall of 0.614, an F1 score of 0.677, and an AUPRC of 0.847. The smaller evaluation subset should be considered when interpreting comparisons involving this baseline. On $\text{PDB}_{2023}$, \M{} achieves an F1 score of 0.754, exceeding RNA-FM's 0.699 by 0.055. CONTRAfold also exhibits a notable performance pattern: although its F1 score on bpRNA is 0.567, it achieves 0.640 on $\text{PDB}_{2023}$, which is comparable to several deep learning methods.

\textbf{Performance by Base-Pair Type}\quad
To further evaluate the specific strengths of \M{}, we conduct an analysis of predicted base-pair types. We chose two typical methods, RNA-FM and CONTRAfold, for comparison. We assess performance on Watson-Crick base pairs, wobble pairs, and non-canonical base pairs. As shown in Table~\ref{tab:base_pairing}, \M{} achieves F1 scores of 0.773 for WC pairs, 0.453 for wobble pairs, and 0.302 for NC pairs. This superior capability to discern a comprehensive spectrum of base-pairing interactions underscores the advanced predictive power and versatility of \M{}.

\begin{figure}[t!]
    \centering
    \includegraphics[width=1\textwidth]{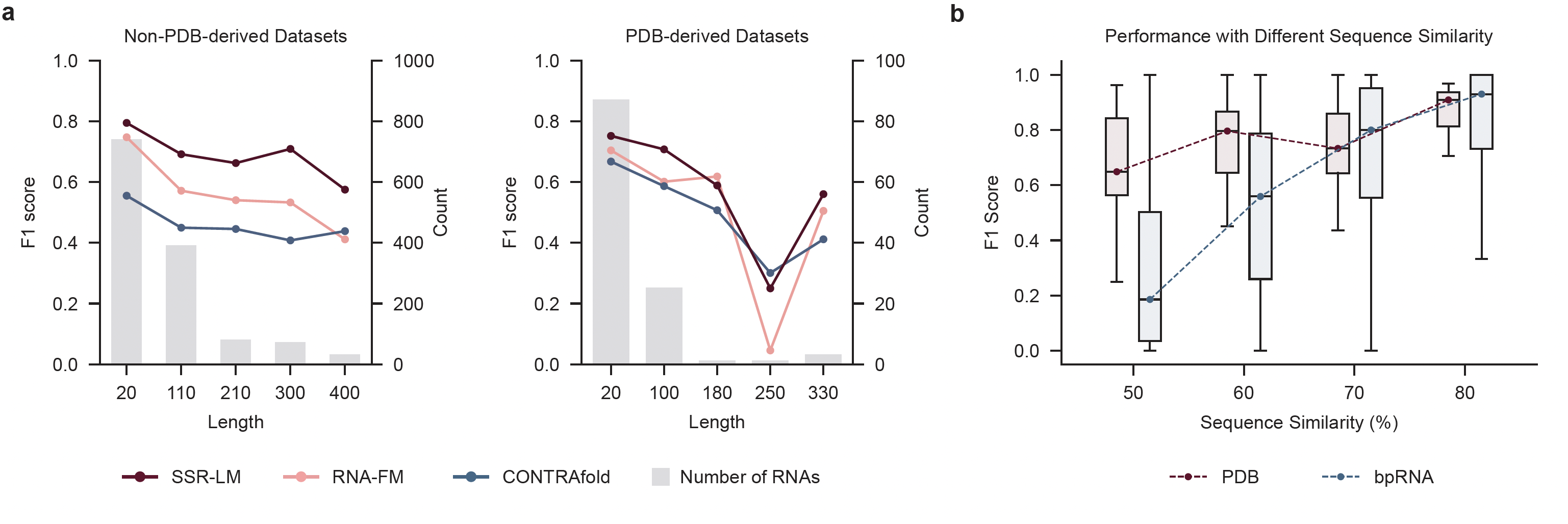}
    \vspace{-15pt}
    \caption{(a) Performance across varying sequence lengths. (b) Performance based on sequence similarity to the training set.}
    \label{fig:secondary_structure_results}
    \vspace{-15pt}
\end{figure}

\textbf{Performance Across Sequence Lengths}\quad
We investigate \M{}'s adaptability to varying RNA sequence lengths (Figure~\ref{fig:secondary_structure_results}a). On both the bpRNA and $\text{PDB}_{2023}$ datasets, F1 scores for most methods generally decrease as sequence length increases. \M{} maintains robust performance on bpRNA for sequences between 20 and 300 nt. On $\text{PDB}_{2023}$, while all methods perform well on shorter sequences, their F1 scores drop more significantly for RNAs exceeding 250 nt. In this challenging long-chain regime, \M{} shows superior adaptability and delivers markedly better predictive accuracy.

\textbf{Performance Based on Sequence Similarity}\quad
We examine \M{}'s performance on sequences with varying similarity to its training set (Figure~\ref{fig:secondary_structure_results}b). On the bpRNA dataset, F1 scores improve as sequence similarity increases. But this relationship is much weaker for the PDB dataset. Here, \M{} maintains strong F1 scores even with low training set similarity, and higher similarity does not yield noticeable improvements. This suggests sequence similarity provides little predictive benefit for the diverse, experimentally determined RNAs in the PDB dataset. Consequently, models rely more on their learned generalization abilities for such complex datasets.

\vspace{-5pt}
\subsubsection{Generalization Evaluation}

\vspace{-7pt}

\noindent
\begin{minipage}[t]{0.55\textwidth}
\vspace{0pt}

\textbf{Performance on Unseen CASP16 Targets}\quad To assess the model's generalization ability on novel and complex RNA structures, we evaluated its performance on the CASP16 benchmark. Because our training data include only structures released before April 2023, CASP16 serves as a stringent temporal holdout set.

\end{minipage}
\hfill
\begin{minipage}[t]{0.42\textwidth}
\vspace{-5pt}
\centering

\captionsetup{type=table}
\caption{Performance on CASP16.}
\label{tab:casp16}

\small
\setlength{\tabcolsep}{4pt}
\begin{tabular}{lcc}
    \toprule
    \vspace{-2pt}
    Methods & F1 score & AUPRC \\
    \midrule
    CONTRAfold & 0.505 & 0.612 \\
    RNA-FM     & 0.496 & 0.462 \\
    ERNIE-RNA  & 0.416 & 0.412 \\
    RiNALMo    & 0.484 & 0.441 \\
    \rowcolor{lm_purple}
    \M{} & \textbf{0.635} & \textbf{0.645} \\
    \bottomrule
\end{tabular}

\end{minipage}

As detailed in Table~\ref{tab:casp16}, \M{} achieves an F1 score of 0.635, the highest among the evaluated methods. The superior performance on these challenging blind-test targets highlights \M{}'s robust generalization capabilities and its potential for real-world RNA structure prediction applications.

\begin{figure}[tb]
    \centering
    \includegraphics[width=1\textwidth]{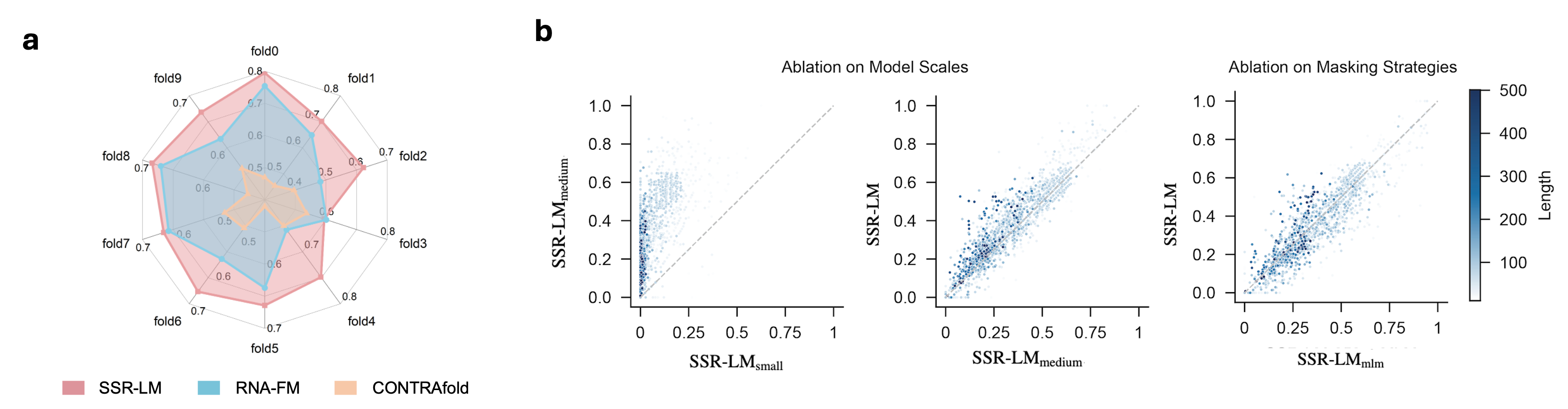}
    \caption{(a) Cross-family generalization performance. (b) Unsupervised prediction performance across model sizes and pre-training tasks.}
    \label{fig:generalization_results}
\end{figure}

\textbf{Cross-Family Generalization}\quad
We further benchmark cross-family performance using the classifications from Rfam, which organizes RNAs into 290 distinct families within our $\text{PDB}_{2023}$ dataset based on sequence and structure consensus~\citep{kalvari2021rfam}. We perform a 10-fold cross-validation where, in each fold, a random subset of families constitutes the unseen test set. As detailed in Figure~\ref{fig:generalization_results}a, \M{} achieves an average F1 score of 0.679. This represents a substantial margin of +0.052 over the next-best method, RNA-FM (F1 score of 0.627), underscoring \M{}'s strong ability to generalize to entirely novel RNA families.

\subsection{Tertiary Structure Prediction}

\textbf{Performance on Tertiary Structure Prediction}\quad
On this task, \M{} achieves an average lDDT of 0.55, compared with 0.51 for RNA-FM (Figure~\ref{fig:lddt}). On the same targets, \M{} also achieves a higher F1 score for secondary structure prediction, scoring 0.758 compared with 0.734 for RNA-FM. These results show that \M{} improves both secondary and tertiary structure prediction for complex RNAs.

\begin{figure}[b]
    \centering
    \vspace{-0.5cm}
    \includegraphics[width=0.85\textwidth]{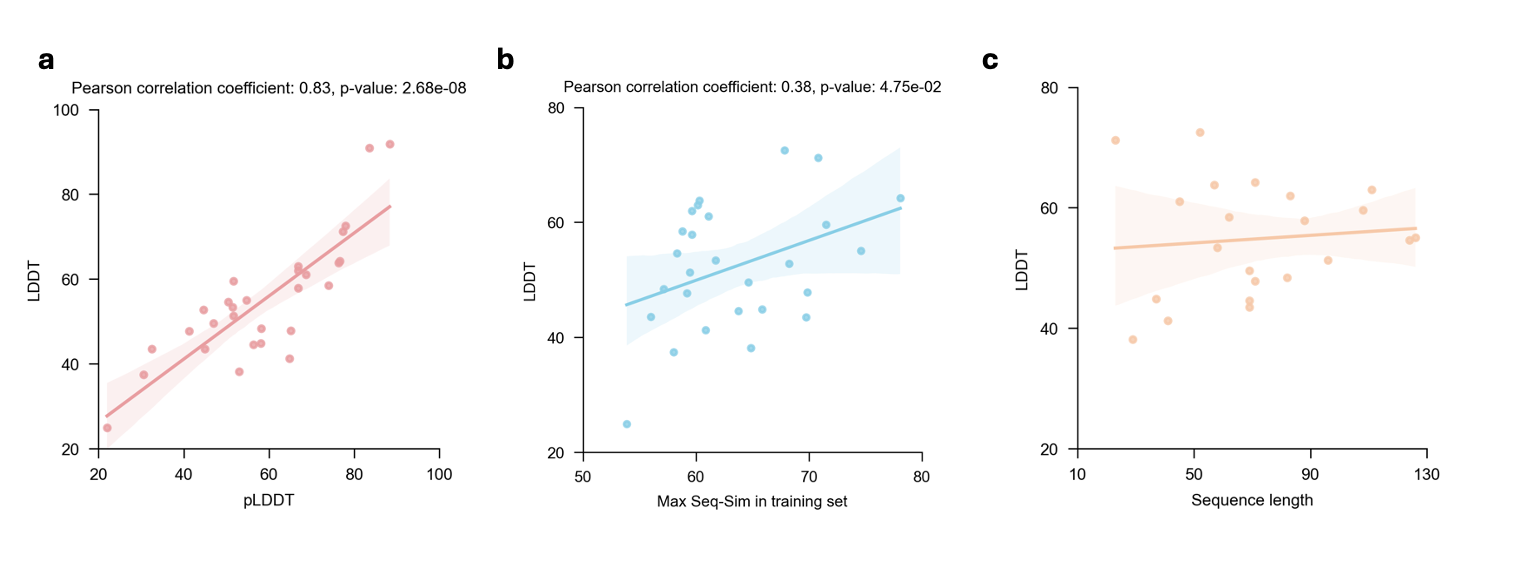}
    \vspace{-0.3cm}
    \caption{(a) Correlation between predicted lDDT scores and ground-truth lDDT scores. (b) Correlation between achieved lDDT scores and sequence similarity to the training set. (c) Correlation between achieved lDDT scores and sequence length.}
    \label{fig:plddt_correlation}
\end{figure}

\textbf{Reliability of Self-Estimated Confidence Scores}\quad
Furthermore, we evaluate the reliability of \M{}'s predicted lDDT (pLDDT) scores, observing a strong Pearson correlation ($r = 0.83$) with the ground-truth lDDT (Figure~\ref{fig:plddt_correlation}a). This indicates that \M{}'s confidence metrics are both trustworthy and informative.

\textbf{Performance Analysis Based on Sequence Similarity}\quad
We further assess the generalization capabilities of \M{} by examining the relationship between achieved lDDT scores of the test targets and their sequence similarities to the training set. In this analysis, \M{} exhibited a Pearson correlation of 0.38 (Figure~\ref{fig:plddt_correlation}b). This correlation suggests that \M{}'s predictions rely less on sequence homology, indicating superior generalization to novel RNA structures.

\textbf{Performance Analysis Based on Sequence Length}\quad
\M{} exhibited consistent predictive accuracy across the spectrum of RNA lengths considered. This stability in performance is substantiated by a very low Pearson correlation coefficient ($r = 0.1$) observed between the sequence length and the resulting lDDT scores, as depicted in Figure~\ref{fig:plddt_correlation}c.

\subsection{Ablation Studies}

We conduct ablation studies to evaluate the impact of model scales and pre-training strategies on both unsupervised and supervised secondary structure prediction.

\textbf{Unsupervised Evaluation}\quad
As illustrated in Figure~\ref{fig:generalization_results}b, we compare the unsupervised prediction performance between models of different sizes and models using different pre-training tasks. The results show that larger models consistently outperform smaller ones, with the majority of data points lying above the diagonal line. Similarly, our proposed SSM shows a clear advantage over the standard MLM task. A key observation is that for both comparisons, the data points for longer RNA sequences (indicated by darker blue) are skewed more significantly towards the top-left. This suggests that the performance gain from a larger model capacity and the SSM is particularly pronounced for longer RNAs, highlighting their superior ability to model complex long-range dependencies compared to smaller models or a simple MLM objective.

\textbf{Supervised Evaluation}\quad
For the supervised setting, we benchmark different models on both bpRNA and  $\text{PDB}_{2023}$. The results, summarized in Table~\ref{tab:pretrain_task}, show that after fine-tuning, the SSM pre-trained models achieve the highest F1 scores across all model sizes (8M, 150M, 650M) on both datasets. This confirms the robust advantage of our pre-training strategy. Furthermore, we observe a notable trend on the PDB dataset: while the SSM and SM models benefit significantly from increased model size, the performance of the MLM-based model saturates, showing only marginal improvement as its size increases from 8M to 650M (0.695 to 0.705). This discrepancy suggests that for the intricate and often non-canonical structures in the PDB dataset, a generic task like MLM is insufficient for larger models to leverage their increased capacity. In contrast, the SSM task provides a more suitable inductive bias for RNA structure, enabling effective scaling and performance improvement.

\begin{table}[t]
    \caption{Performance across pre-training tasks and model sizes on bpRNA and $\mathrm{PDB}_{2023}$.}
    \centering
    \setlength{\tabcolsep}{0.85mm}
    \resizebox{\linewidth}{!}{
    \begin{tabular}{cccccccccccccc}
        \toprule
        \multirow{2}{*}{Dataset} & \multirow{2}{*}{Pre-training Task} & \multicolumn{4}{c}{650M} & \multicolumn{4}{c}{150M} & \multicolumn{4}{c}{8M} \\
        \cmidrule(lr){3-6} \cmidrule(lr){7-10} \cmidrule(lr){11-14}
        & & \textit{Precision} & \textit{Recall} & \textit{F1 Score} & \textit{AUPRC} & \textit{Precision} & \textit{Recall} & \textit{F1 Score} & \textit{AUPRC} & \textit{Precision} & \textit{Recall} & \textit{F1 Score} & \textit{AUPRC} \\
        \midrule
        \multirow{3}{*}{bpRNA} & MLM & 0.785 & 0.711 & 0.736 & 0.754 & 0.753 & 0.680 & 0.697 & 0.710 & 0.716 & 0.637 & 0.652 & 0.664 \\
         & SM & 0.795 & 0.714 & 0.742 & 0.759 & 0.760 & 0.693 & 0.712 & 0.731 & 0.694 & 0.607 & 0.622 & 0.628 \\
         & SSM & \cellcolor{lm_purple}\textbf{0.813} & \cellcolor{lm_purple}\textbf{0.732} & \cellcolor{lm_purple}\textbf{0.747} & \cellcolor{lm_purple}\textbf{0.778} & \cellcolor{lm_purple}\textbf{0.777} & \cellcolor{lm_purple}\textbf{0.715} & \cellcolor{lm_purple}\textbf{0.729} & \cellcolor{lm_purple}\textbf{0.749} & \cellcolor{lm_purple}\textbf{0.731} & \cellcolor{lm_purple}\textbf{0.650} & \cellcolor{lm_purple}\textbf{0.668} & \cellcolor{lm_purple}\textbf{0.682} \\
        \midrule
        \multirow{3}{*}{$\text{PDB}_{2023}$} & MLM & 0.779 & 0.664 & 0.705 & 0.710 & 0.779 & 0.660 & 0.701 & 0.705 & 0.768 & 0.658 & 0.695 & 0.704 \\
         & SM & 0.786 & 0.672 & 0.714 & 0.713 & 0.780 & 0.665 & 0.704 & 0.705 & 0.772 & 0.655 & 0.693 & 0.700 \\
         & SSM & \cellcolor{lm_purple}\textbf{0.818} & \cellcolor{lm_purple}\textbf{0.712} & \cellcolor{lm_purple}\textbf{0.754} & \cellcolor{lm_purple}\textbf{0.742} & \cellcolor{lm_purple}\textbf{0.793} & \cellcolor{lm_purple}\textbf{0.684} & \cellcolor{lm_purple}\textbf{0.722} & \cellcolor{lm_purple}\textbf{0.719} & \cellcolor{lm_purple}\textbf{0.782} & \cellcolor{lm_purple}\textbf{0.664} & \cellcolor{lm_purple}\textbf{0.707} & \cellcolor{lm_purple}\textbf{0.711} \\
        \bottomrule
    \end{tabular}
    }
    \label{tab:pretrain_task}
\end{table}

\textbf{Latent Space Analysis of Pre-training Strategies}\quad We analyze the latent space representations learned by \M{} through two pre-training tasks. For this, we use embeddings of 10,000 sequences from 27 families, covering four major RNA types (rRNA, snRNA, tRNA, and ribozyme) from Rfam. Using UMAP to project these embeddings (Figure~\ref{fig:umap}), we observe that both the SSM and MLM models can distinguish between RNA types, but SSM pre-training results in much clearer clustering, particularly for ribozymes. More details are in \autoref{sec:appendix}.

\section{Conclusion}
In this work, we introduce SSR-LM, an RNA language model featuring a novel pre-training task called secondary structure-aware span masking. Our experiments on both secondary and tertiary RNA structures validate that integrating structural information into the pre-training task can enhance structure prediction capabilities. As a result, SSR-LM achieves SOTA results and also shows strong generalization across RNA types and families. Our findings indicate that the performance benefits from the SSM task, model size, and pre-training data. In addition, we presented a new PDB-derived benchmark dataset. We hope that our work can inspire further exploration of RNA language models.

\clearpage
\bibliographystyle{ssrlm}
\bibliography{references}

\clearpage
\appendix
\section{Appendix}
\input{appendix}

\end{document}

%% file: appendix.tex
\setcounter{figure}{0}
\setcounter{table}{0}
\renewcommand*{\thefigure}{S\arabic{figure}}
\renewcommand{\thetable}{S\arabic{table}}

\label{sec:appendix}
\subsection{Experimental Setting Details}

\subsubsection{Pre-training Details}

\textbf{Dataset}\quad We used CONTRAfold to predict the RNA secondary structures of our 3.1 million sequences for SSM. This choice was based on several key considerations: (1) Our SSM task primarily focuses on masking stem regions. For these core structures, the predictive performance of most models, including the computationally efficient CONTRAfold, is largely comparable. (2) Computational resources were a critical factor. We estimated that using a state-of-the-art deep learning predictor would have required over 1500 GPU-hours for inference, which was impractical for our large-scale experiment. (3) CONTRAfold introduces a beneficial modeling bias. As a dynamic programming-based method, it guarantees that all predicted structures are physically valid (i.e., properly nested and without pseudoknots), ensuring a high-quality structural prior without the need for post-processing.

\textbf{Training Details}\quad In the pre-training stage, ncRNAs with predicted secondary structures and non-ncRNAs are sampled at a 1:1 ratio per batch. For each ncRNA, secondary structure-aware span masking (SSM) and span masking (SM) are selected with equal probability. All non-ncRNAs use SM. Here, we set the SM length $j = 3$. This has been well-established in the T5 paper~\citep{raffel2020exploring}. We use sequence packing and set both the batch size and the maximum sequence length to 1024. The \M{} model is trained over 175,000 iterations with a learning rate of $1 \times 10^{-4}$. \M{} is trained on 8 NVIDIA A100-80G GPUs for 7 days. We use the AdamW optimizer with a weight decay of 0.01.

\subsubsection{Fine-tuning Details}
\textbf{Dataset}\quad
To construct the PDB secondary structure dataset, we followed the procedure described for SPOT-RNA~\citep{singh2019spotrna}. We downloaded 16,110 RNA structures deposited in the PDB before April 2023 and used DSSR to extract their secondary structures. We then used MMseqs2 to filter the training subsets at two minimum sequence identity cutoffs (80\% and 100\%). At a 100\% identity cutoff, there are 2,029 unique sequences, of which 1,389 have annotated Rfam families and types. These are used for unsupervised secondary structure prediction and cross-family evaluation. We did not choose a stricter cutoff, as this would result in too few sequences in some categories. For supervised secondary structure prediction, we used the 80\% identity cutoff, resulting in 602 sequences. For the CASP16 dataset, to ensure a meaningful and fair comparison, we excluded all homo-oligomeric targets for which all evaluated methods yielded an F1 score near 0; thus, the final test set contains 8 targets: R1209, R1211, R1242, R1261, R1262, R1263, R1283, and R1296.

\textbf{Unsupervised Secondary Structure Prediction}\quad
We use the same training objective as ESMFold~\citep{lin2023evolutionary,rao2020transformer}. To fit \(\beta\), let \(\mathcal{D}\) be a set of training RNAs, \(k\) be a minimum sequence separation, and \(\lambda\) be a regularization weight. The objective can then be defined as follows:

\begin{equation}
    \mathcal{L}(\mathcal{D}; \beta) = \prod_{d \in \mathcal{D}} \prod_{i=1}^{L_d - k} \prod_{j=i+k}^{L_d} p(c_{ij}^d; \beta)
\end{equation}

\begin{equation}
    \hat{\beta} = \max_\beta \mathcal{L}(\mathcal{D}; \beta) + \frac{1}{\lambda} \sum_{l=1}^L \sum_{h=1}^H |\beta_{lh}|
\end{equation}

We fit the parameters \(\beta\) using PyTorch and do not backpropagate the gradients through the attention weights. In total, our model learns \(LH + 1\) parameters, many of which are zero thanks to the \(L_1\) regularization. Following ESMFold, we train all logistic regression models with $|\mathcal{D}| = 20$, $\lambda = 0.15$, and $k = 6$.

\textbf{Supervised Secondary Structure Prediction}\quad
For each dataset, we train \M{} for 100 epochs with a batch size of 2 and a learning rate of $1 \times 10^{-4}$. The cosine learning rate schedule is employed with a warm-up period of 10 epochs. We utilize the AdamW optimizer with a weight decay of 0.01.

\textbf{Tertiary Structure Prediction}\quad
We obtained the initial training set from the 13 April 2022 PDB snapshot. It comprised 13,379 RNA chains. We excluded chains longer than 256 nucleotides or shorter than 16 nucleotides, as well as those with a resolution greater than 4~\AA{}. We then used MMseqs2 to remove sequences that exceeded the 80\% cutoff. We selected 6 samples from CASP15 and 29 samples from RNA-Puzzles~\citep{RNA-Puzzles}, which encompass experimentally determined RNA structures from RNA community challenges. Notably, there is no overlap between these evaluation samples and the training dataset. The \M-based tertiary structure prediction module was trained for 300,000 steps with a learning rate of $3\times10^{-4}$, utilizing 8 NVIDIA A100-80G GPUs.

\subsubsection{Baseline Implementation Details}

\textbf{Checkpoints and Pre-trained Models}\quad For all baseline models, we utilized the officially released checkpoints provided by the original authors whenever they were available, ensuring our comparisons are based on the models as presented in their respective publications. However, some specific handling was required. We noted that the results reported in the RiNALMo cross-type evaluation paper were anomalous; therefore, we reproduced these specific experimental results. To evaluate ERNIE-RNA on CASP16, we used the publicly released model weights trained on the RNA3D dataset and did not perform any retraining ourselves.

\textbf{Post-processing}\quad A critical step in our evaluation pipeline was the removal of all post-processing procedures for all baseline models. This ensures a fair and accurate calculation of the Area Under the Precision-Recall Curve (AUPRC), which can be skewed by model-specific heuristics. For RiNALMo, this specifically involved disabling \texttt{allow\_flexible\_pairings} while enabling \texttt{allow\_sharp\_loops} and \texttt{allow\_nc\_pairs}.

\textbf{CONTRAfold on Atom-1}\quad Saved posterior probabilities cover 106 of the 112 test structures (53 of 57 clusters). Structures 7MKT, 7PS8, 7Q48, 7Q6L, 7QA2, and 7SXP lack saved predictions and are excluded. We form symmetric contact probability matrices and predict contacts with probability greater than 0.5. Precision, recall, and F1 are averaged over the 106 structures, without cluster averaging. AUPRC uses trapezoidal integration of the precision--recall curve after pooling probabilities and labels over all contact matrix entries. The resulting precision, recall, F1, and AUPRC are 0.933190, 0.614152, 0.677128, and 0.847069, respectively (Table~\ref{tab:testV1}).

\textbf{Training Protocol}\quad In cases where a model required retraining, we followed a consistent and standardized procedure. We adopted the batch sizes reported in the original papers and performed a grid search for the optimal learning rate for each model across the set \{5e-5, 1e-4, 5e-4\}. The final model checkpoint selected for evaluation was the one that achieved the best F1 score on the designated validation set.

\subsubsection{Evaluation Metrics}
For unsupervised secondary structure prediction, we report precision, following ESMFold~\citep{lin2023evolutionary}. For supervised secondary structure prediction, we employ the widely used F1 score as our primary evaluation metric. Because there are far fewer positive contacts than negative ones in RNA, we also report the area under the precision-recall curve (AUPRC) for a more comprehensive assessment. For tertiary structure prediction, we adopt the local Distance Difference Test (lDDT) score as our metric.

\textbf{Contact-level Definitions}\quad
For RNA $d$, let $Y^{(d)}$ be its binary reference contact matrix, $P^{(d)}$ its predicted probability matrix, and $\Omega_d$ the set of evaluated nucleotide pairs. At a probability threshold $\tau$, the binary prediction is $\widehat{Y}^{(d)}_{ij}=\mathbb{I}[P^{(d)}_{ij}>\tau]$. True positives, false positives, and false negatives are counted over the same set $\Omega_d$. The corresponding scores are
\begin{equation}
    \mathrm{Precision}_d=\frac{\mathrm{TP}_d}{\mathrm{TP}_d+\mathrm{FP}_d},\qquad
    \mathrm{Recall}_d=\frac{\mathrm{TP}_d}{\mathrm{TP}_d+\mathrm{FN}_d},\qquad
    \mathrm{F1}_d=\frac{2\mathrm{TP}_d}{2\mathrm{TP}_d+\mathrm{FP}_d+\mathrm{FN}_d}.
\end{equation}
These equations give the unsmoothed definitions; the CONTRAfold evaluation adds $10^{-11}$ to each numerator and denominator. These quantities describe a single operating threshold. AUPRC instead summarizes the precision--recall trade-off as the threshold varies. For the CONTRAfold Atom-1 results described above, $\tau=0.5$ and $\Omega_d$ contains the entries of the full contact matrix.

\textbf{Aggregation across RNAs}\quad
For $N$ evaluated RNAs, a macro-average gives each RNA equal weight:
\begin{equation}
    \overline{\mathrm{Precision}}=\frac{1}{N}\sum_{d=1}^{N}\mathrm{Precision}_d,\qquad
    \overline{\mathrm{Recall}}=\frac{1}{N}\sum_{d=1}^{N}\mathrm{Recall}_d,\qquad
    \overline{\mathrm{F1}}=\frac{1}{N}\sum_{d=1}^{N}\mathrm{F1}_d.
\end{equation}
Consequently, the reported mean F1 need not equal the harmonic mean of the reported mean precision and recall. This distinction is relevant when RNAs differ in length and contact density. For the CONTRAfold Atom-1 evaluation, AUPRC is obtained by pooling the probabilities and labels and applying trapezoidal integration to the resulting precision--recall curve. This pooled statistic gives equal weight to evaluated matrix entries, whereas the macro-averaged scores give equal weight to RNA structures. The two summaries therefore answer different questions about performance.

\subsection{Dataset Overview}
\label{sec:appendix_data_versions}

\textbf{Benchmark Overview}\quad
Table~\ref{tab:dataset_overview} summarizes the datasets used in this paper. The ArchiveII benchmark is a curated collection of 3,975 RNA sequences with curated secondary-structure annotations, covering 10 RNA classes. The bpRNA dataset contains 13,419 sequences and is split into training, validation, and test sets.

\begin{table}[htbp]
    \caption{Dataset and subset overview. Split counts are listed in training / validation / test order where specified.}
    \centering
    \small
    \begin{tabular}{@{}p{0.29\linewidth}p{0.18\linewidth}p{0.46\linewidth}@{}}
        \toprule
        Dataset or subset & Size & Role and partition \\
        \midrule
        ArchiveII & 3,975 sequences & Secondary structure benchmark covering 10 RNA classes. \\
        bpRNA & 13,419 sequences & Supervised split: 10,814 / 1,300 / 1,305. \\
        $\mathrm{PDB}_{2023}$, 80\% cutoff & 602 sequences & Supervised split: 424 / 61 / 117. \\
        Atom-1 test split & 112 structures & 57 clusters; CONTRAfold predictions cover 106 structures from 53 clusters. \\
        CASP16 reported subset & 8 targets & R1209, R1211, R1242, R1261, R1262, R1263, R1283, R1296. \\
        Tertiary structure test & 35 targets & 29 RNA-Puzzles structures and 6 CASP15 targets. \\
        \bottomrule
    \end{tabular}
    \label{tab:dataset_overview}
\end{table}

\subsection{Additional Results}

\subsubsection{Base-pair-specific Results}
Table~\ref{tab:base_pairing} reports the F1 scores for Watson--Crick (WC), wobble, and non-canonical (NC) base pairs, complementing the analysis in the main text.

\begin{table}[htbp]
    \caption{F1 scores by model and base-pair type.}
    \centering
    \begin{tabular}{cccc}
        \toprule
        Methods       & WC pair & Wobble pair & NC pair \\ \midrule
        CONTRAfold  & 0.675   & 0.336       & 0.129   \\
        RNA-FM      & 0.721   & 0.366       & 0.252   \\
        \M{}        & \cellcolor{lm_purple}\textbf{0.773}   & \cellcolor{lm_purple}\textbf{0.453}   & \cellcolor{lm_purple}\textbf{0.302} \\ \bottomrule
    \end{tabular}
    \label{tab:base_pairing}
\end{table}

Relative to RNA-FM, the reported F1 improvements are $0.052$ for WC pairs, $0.087$ for wobble pairs, and $0.050$ for NC pairs. These are absolute differences on the 0--1 F1 scale. The largest gain in this comparison occurs for wobble pairs, while NC pairs remain the most difficult category, with an F1 of $0.302$ even for \M{}. Thus, the improvement extends beyond WC pairing, but the results also indicate substantial remaining room for recovering non-canonical interactions.

\subsubsection{Tertiary Structure Results}
\begin{figure}[htbp]
    \centering
    \includegraphics[width=1\textwidth]{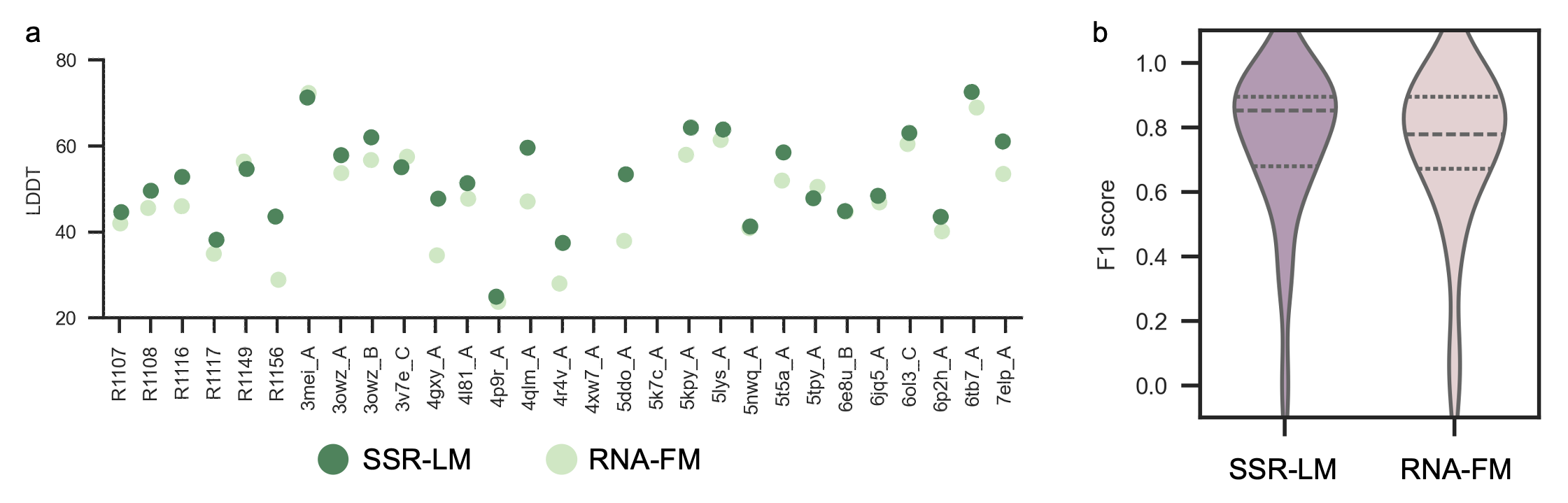}
    \caption{Performance on the tertiary structure test set. (a) lDDT scores for individual targets. (b) Distributions of secondary structure F1 scores for SSR-LM and RNA-FM.}
    \label{fig:lddt}
\end{figure}

Figure~\ref{fig:lddt} compares SSR-LM and RNA-FM on the tertiary structure test set.

\subsubsection{Latent Space Analysis of Pre-training Strategies}

\begin{figure}[htbp]
    \centering
    \includegraphics[width=0.75\textwidth]{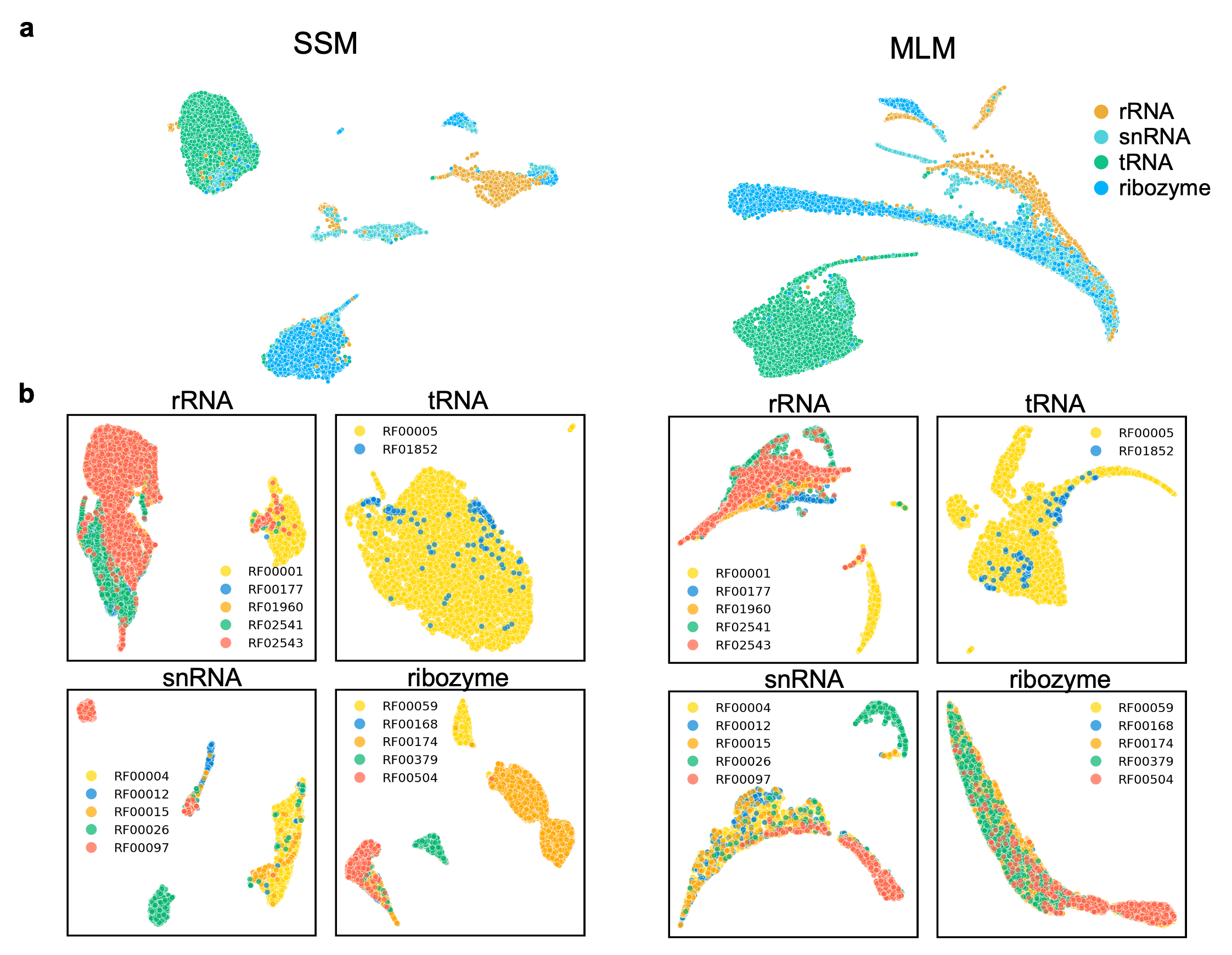}
    \caption{UMAP projections of \M{} embeddings for 10,000 sequences from 27 Rfam families. The left and right columns show SSM and MLM pre-training, respectively. (a) Sequences colored by RNA type (rRNA, snRNA, tRNA, or ribozyme). (b) Sequences colored by family within each RNA type.}
    \label{fig:umap}
\end{figure}

We analyzed the latent space of embeddings from 10,000 RNA sequences across 27 families and four major types from Rfam. A UMAP projection (Figure~\ref{fig:umap}) shows that while both SSM and MLM pre-training can distinguish RNA types, SSM provides significantly clearer clustering, especially for ribozymes. Furthermore, within each RNA type, the SSM-trained model effectively separated different families, a task where the MLM-trained model struggled, particularly with ribozymes and rRNA.

This visualization provides a qualitative view of the embedding organization. Local groupings in two dimensions help inspect whether sequences with shared annotations occupy similar regions, but neither the separation of plotted clusters nor their relative positions constitute a quantitative family-classification result. The UMAP analysis therefore complements the cross-family structure-prediction evaluation rather than replacing it.

